\documentclass[conference]{IEEEtran}
\IEEEoverridecommandlockouts
\usepackage{cite}
\usepackage{url}
\usepackage{amsmath,amssymb,amsfonts}
\usepackage{algorithmic}
\usepackage{graphicx}
\usepackage{textcomp}
\usepackage{xcolor}
\usepackage[capitalise]{cleveref}
\def\BibTeX{{\rm B\kern-.05em{\sc i\kern-.025em b}\kern-.08em
    T\kern-.1667em\lower.7ex\hbox{E}\kern-.125emX}}
\begin{document}

\title{Multi-Partner Project: SustainML - A Framework for Sustainable Machine Learning}

\author{\IEEEauthorblockN{Daniel Geißler\IEEEauthorrefmark{1}\IEEEauthorrefmark{2}, Raul Sanchez-Mateos Lizano\IEEEauthorrefmark{3}, Bo Zhou\IEEEauthorrefmark{1}\IEEEauthorrefmark{2}, Mengxi Liu\IEEEauthorrefmark{1}, Paul Lukowicz\IEEEauthorrefmark{1}\IEEEauthorrefmark{2},\\
Jaime Martin Losa\IEEEauthorrefmark{3},
Vladimir Rybalkin\IEEEauthorrefmark{2}, Mohamed Moursi\IEEEauthorrefmark{2}, Christian Weis\IEEEauthorrefmark{2},\\
Eya Ben Chaaben\IEEEauthorrefmark{4}, Janin Koch\IEEEauthorrefmark{4},
Bob Pepin\IEEEauthorrefmark{5}, Raghavendra Selvan\IEEEauthorrefmark{5},
Niccolo Avogaro\IEEEauthorrefmark{6}, Mattia Rigotti\IEEEauthorrefmark{6}}
\IEEEauthorblockA{\IEEEauthorrefmark{1}German Research Center for Artificial Intelligence (DFKI), Kaiserslautern, Germany}
\IEEEauthorblockA{\IEEEauthorrefmark{2}RPTU Kaiserslautern-Landau, Kaiserslautern, Germany}
\IEEEauthorblockA{\IEEEauthorrefmark{3}eProsima, Madrid, Spain}
\IEEEauthorblockA{\IEEEauthorrefmark{4}Inria, Paris, France}
\IEEEauthorblockA{\IEEEauthorrefmark{5}University of Copenhagen, Copenhagen, Denmark}
\IEEEauthorblockA{\IEEEauthorrefmark{6}IBM Research, Zurich, Switzerland}
}

\maketitle

\begin{abstract}
Machine Learning (ML) drives innovation across science, industry, and everyday life, but its growing computational and energy demands create a rising environmental footprint. 
SustainML is a Horizon Europe project establishing an application-aware, life-cycle-oriented model–hardware co-design framework for sustainable and energy-efficient ML. 
The project introduces life-cycle assessment methods to identify avoidable inefficiencies and integrates energy awareness throughout the ML pipeline, from design and training to deployment and reuse. 
By combining cross-layer optimization, efficient hardware architectures, and human-centric design, SustainML unifies scattered research on efficiency into a transparent, usable framework that enables truly sustainable Artificial Intelligence (AI).
SustainML started in October 2022 and is currently in its final project phase, ending in June 2026. 
The project is a multinational collaboration of research institutes, universities, and companies across Europe.
\end{abstract}


\section{Introduction}

Artificial Intelligence (AI) is a driving force behind digital transformation across domains such as healthcare, mobility, and manufacturing~\cite{bcg2025digitalai}. 
However, the rapid growth of AI workloads has created an unprecedented demand for computation, memory bandwidth, and power~\cite{srivathsan2024ai}. 
Modern large-scale models saturate accelerator clusters for weeks, pushing data-centre energy consumption and carbon emissions to unsustainable levels~\cite{chen2025electricity}. Training a single transformer can emit up to 284 metric tons of CO\(_2\), which is comparable to the annual footprint of dozens of European citizens~\cite{strubell2020energy}.
As AI scales faster than hardware efficiency, energy consumption rather than compute availability is becoming the fundamental bottleneck of progress~\cite{chen2025electricity}.

Conventional ML development ecosystems, such as PyTorch~\cite{paszke2019pytorch} and TensorFlow~\cite{abadi2016tensorflow}, abstract away the underlying hardware. They optimise for accuracy and throughput but remain largely unaware of power, data-movement cost, and thermal constraints. This abstraction gap results in redundant training cycles, oversized models, and inefficient hardware utilisation—together forming what SustainML defines as \emph{AI-waste}: avoidable computation and data movement that deliver marginal performance gains while incurring substantial energy and carbon overhead. Indeed, recent benchmarking efforts demonstrate that energy-efficiency is now a first-class metric in ML system design~\cite{tschand2024mlperf}. Furthermore, comparative studies across frameworks reveal that even for the same task, differences in hardware-software mappings can lead to significant variance in energy consumption~\cite{aquino2024energy}\cite{alizadeh2024green}.

The \textbf{SustainML}\footnote{\url{https://sustainml.eu}; \url{https://cordis.europa.eu/project/id/101070408}} project addresses this challenge by embedding sustainability as a design-time and run-time objective in machine-learning systems. It develops a life-cycle-oriented model–hardware co-design framework that exposes power, bandwidth, and carbon metrics directly to developers. SustainML aims to make energy-aware model development as natural as accuracy optimisation, integrating cross-layer hardware exploration, adaptive compilation, and human-in-the-loop feedback.

\begin{figure*}[!t]
\centering
    \includegraphics[width=0.9\linewidth]{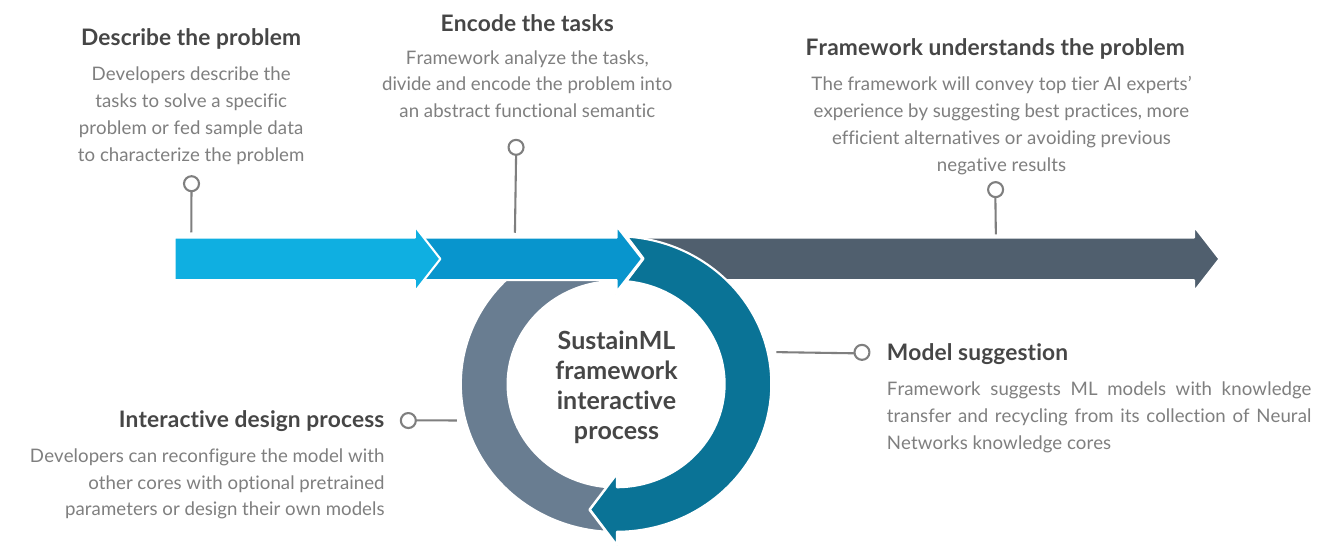}
\caption{The SustainML interactive process connects problem definition, semantic encoding, model suggestion, and expert feedback within a shared knowledge and sustainability layer.}
\label{fig:process}
\end{figure*}

\section{Project Objectives}

SustainML establishes a holistic framework that couples energy-aware model design with hardware–software co-optimization and human-centric transparency. The project’s objectives correspond to the main stages of its interactive reasoning process shown in \Cref{fig:process}, which depicts how users move from problem definition to optimized deployment through iterative feedback and problem understanding and solution suggestion.

\begin{enumerate}
    \item \textbf{Problem Description:} Developers describe the task or provide sample data to define the problem scope. The framework analyzes this input to identify relevant machine learning objectives, reducing unnecessary exploratory runs and preventing redundant training.
    \item \textbf{Task Encoding:} The framework encodes tasks into structured semantic representations that relate to data types, algorithms, and hardware properties. This enables efficient reuse of prior solutions and systematic mapping between problems, models, and platforms.
    \item \textbf{Model Suggestion:} Based on the encoded representation and the catalog of reusable \emph{knowledge cores}, the system suggests pre-trained or efficient model architectures based on extracted knowledge from existing knowledge graphs as source, highlighting expected accuracy–energy trade-offs.
    \item \textbf{Interactive Design:} Users can reconfigure or refine these models, integrate alternative components, and observe predicted energy and carbon implications before execution, creating a transparent, human-in-the-loop optimization cycle.
    \item \textbf{Problem Understanding:} The framework incorporates accumulated domain expertise, recommends best practices, flags inefficient configurations, and promotes sustainable design habits across users and domains.
\end{enumerate}

By integrating these stages into a unified workflow, SustainML connects algorithmic reasoning, hardware design, and lifecycle sustainability assessment in a single, coherent toolchain.

\begin{figure*}[!t]
\centering
\includegraphics[width=0.9\linewidth]{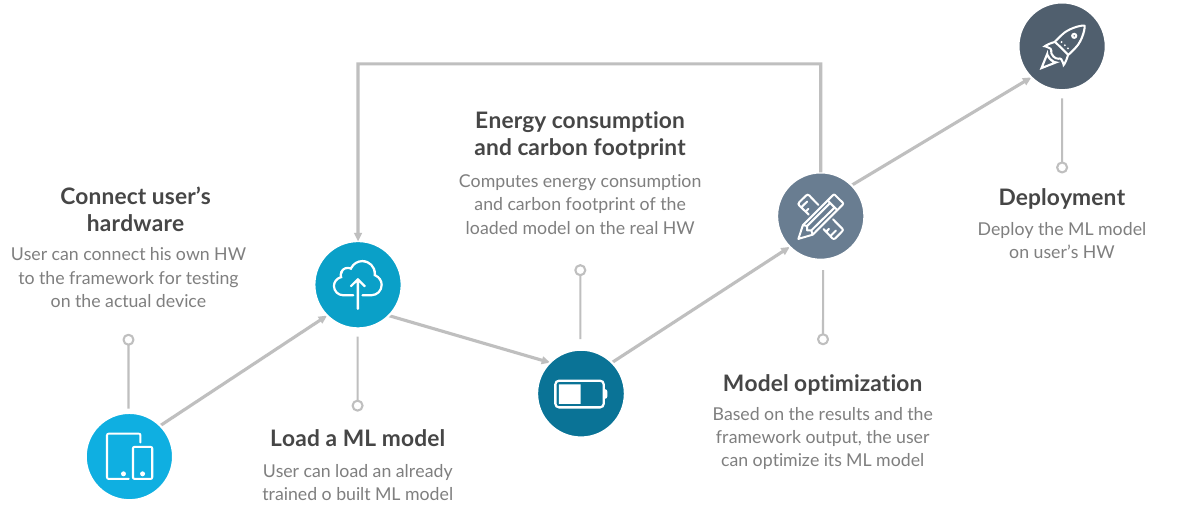}
\caption{SustainML lifecycle framework linking model loading, hardware connection, real-device energy measurement, and iterative optimisation into a continuous feedback loop for sustainable ML development.}
\label{fig:lifecycle}
\end{figure*}

\section{Methodology}

\subsection{AI-Waste as a Scientific Construct}

Extending the notion of electronic waste, \emph{AI-waste} denotes computation, data movement, and hardware activity that do not meaningfully improve model accuracy or utility. 
It includes redundant training, oversized architectures, and inefficient deployments that consume energy without adding value. 
In accelerator systems, such waste often dominates power use, as memory transfers and synchronisation overheads sustain high dynamic power even when computation stalls.

SustainML defines quantitative indicators, \emph{avoidable energy} and \emph{avoidable~$CO_2$}, by comparing a model’s measured energy footprint against an empirically established efficiency reference for equivalent performance. 
This reveals how far a configuration deviates from achievable efficiency across model, compiler, and hardware choices. 
By exposing these indicators throughout the pipeline, SustainML turns inefficiency into a measurable system property and enables targeted optimisation across software and hardware layers, ensuring that each consumed joule contributes to effective learning or inference.

\subsection{Unified Lifecycle Framework}

The SustainML lifecycle follows a five-stage user-driven process that connects model experimentation with real hardware execution and energy-aware optimisation (\Cref{fig:lifecycle}). 
It provides developers with an interactive workflow that links every design decision to its measurable energy and carbon impact through a shared metadata layer capturing power, utilisation, and performance metrics.

\begin{enumerate}
    \item \textbf{Hardware Connection}: The user connects a physical compute device, such as a GPU, FPGA, or embedded platform, to the framework. This enables direct on-target execution and access to live power and telemetry data.  
    \item \textbf{Model Loading}: A trained or custom ML model is imported into the framework, forming the basis for profiling and optimisation on the selected hardware. 
    \item \textbf{Energy and Carbon Measurement}: During operation, SustainML monitors the device’s energy draw, utilisation, and thermal behaviour, deriving an empirical estimate of the model’s $CO_2$ footprint and energy cost.  
    \item \textbf{Model Optimisation}: Based on the collected metrics, users can adjust architectures, quantisation levels, or execution schedules. The updated model is redeployed iteratively, creating a continuous improvement loop between measurement and optimisation.  
    \item \textbf{Deployment and Execution}: The refined model is executed on the connected hardware under monitored conditions, validating efficiency gains and functional performance before reuse or further refinement.  
\end{enumerate}

This application-oriented workflow bridges the gap between model design and its physical energy footprint. 
By embedding hardware feedback directly into the ML development cycle, SustainML enables practitioners to quantify real-world efficiency, identify system bottlenecks, and reduce avoidable energy waste across diverse devices and workloads.

\subsection{Cross-Layer Hardware–Software Co-Design}

True efficiency in ML systems requires co-optimization across algorithms and hardware. SustainML applies a hierarchical design-space exploration methodology that connects high-level ML compilers to low-level hardware synthesis workflows. Energy modeling and parameterized hardware templates are used to evaluate trade-offs between accuracy, throughput, and power, early in the design cycle. Techniques such as approximate computing, dynamic precision scaling, and process-in-memory (PIM) architectures are employed to minimize data-movement energy and computational overhead. Preliminary results show that these co-designed pipelines can achieve order-of-magnitude energy reductions for representative workloads compared to conventional GPU-based implementations.

\subsection{Human-Centric Interaction and Transparency}

\begin{figure*}[!t]
\centering
\includegraphics[width=\linewidth]{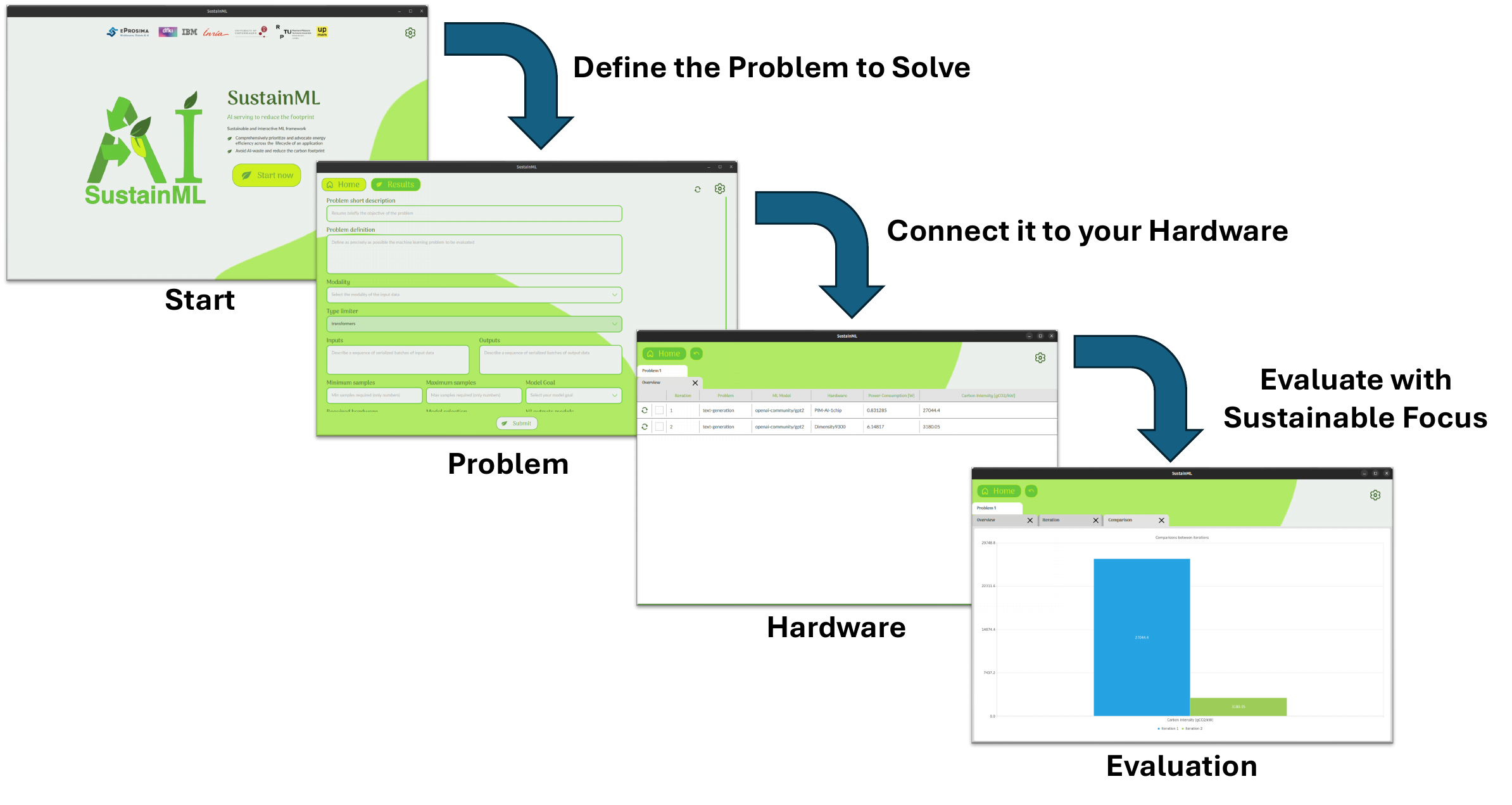}
\caption{SustainML’s human-centric interface enables users to define tasks, run models on real hardware, and visualise energy and carbon metrics for interactive optimisation.}
\label{fig:interface}
\end{figure*}

SustainML transforms energy-aware machine learning from a background process into an interactive design experience. 
The framework’s user interface (\Cref{fig:interface}) provides a visual cockpit where developers move seamlessly from defining their task to executing and analysing it on real hardware. 
Through an intuitive workflow, users describe their ML problem, select available models, and connect physical devices such as GPUs, FPGAs, or edge platforms. 
The interface immediately responds by visualising predicted and measured energy consumption, device utilisation, and carbon footprint in clear, interpretable views. 

Instead of treating sustainability metrics as after-the-fact reports, SustainML integrates them into the development loop itself. 
Users can adjust model parameters, precision settings, or runtime configurations and instantly observe how these changes influence energy efficiency and performance balance. 
Every interaction updates the shared metadata layer, allowing the system to track, compare, and explain design decisions across hardware targets and experiments.

As illustrated in \Cref{fig:interface}, this human-centric interaction model turns the complex process of power profiling and optimisation into an accessible, exploratory workflow. 
Developers are not only informed about energy costs, they actively shape them through direct feedback and control. 
By coupling transparency with interactivity, SustainML establishes a tangible connection between algorithmic design and real-world environmental impact, making efficiency an inherent part of creative model development.

\section{Impact}

SustainML redefines efficiency as a measurable dimension of intelligence itself. By embedding environmental accountability into every stage of the ML lifecycle—from model design to deployment and hardware reuse—the project sets a new standard for sustainable AI innovation in Europe.

\subsection{Environmental and Hardware Sustainability}

At the core of SustainML’s impact is its focus on the hardware–software interface, where most hidden energy waste originates. The project introduces cross-layer co-design methods that connect algorithmic choices with physical parameters such as energy per operation, bandwidth utilization, and thermal dissipation. Through heterogeneous architectures, FPGAs, and PIM accelerators, SustainML demonstrates measurable energy savings compared to conventional GPU execution. These improvements directly reduce $CO_2$ emissions and cooling demands in data centers while extending the operational lifetime of hardware through reuse and recycling.

\subsection{Scientific and Technological Advances}

SustainML’s scientific contribution lies in formalising the concept of \emph{AI-waste} as a measurable property of machine-learning systems and unifying prior work on optimisation, efficiency, and hardware–software co-design into a coherent taxonomy of sustainability metrics. 
At the core of this framework is a knowledge graph that represents relationships between model architectures, training configurations, hardware specifications, and measured efficiency outcomes. 
This structured representation enables systematic reasoning across abstraction layers: it links algorithmic parameters such as depth, precision, or sparsity to physical indicators including power draw, memory bandwidth, and $CO_2$ emissions. 
Through efficient graph-based retrieval and similarity search, the system can identify prior configurations with comparable goals or hardware constraints, allowing knowledge reuse instead of repetitive experimentation. 
In this way, SustainML transforms empirical efficiency data into reusable knowledge objects, supporting continual learning of sustainable design patterns. 
By combining the formal definition of AI-waste with this dynamic knowledge representation, the project establishes a research foundation for quantifiable, explainable, and recyclable optimisation in machine-learning systems.

\subsection{Industrial and Societal Relevance}

For industry, SustainML delivers practical methods for integrating energy and carbon awareness into data-center operations, training workflows, and edge deployment. These methods reduce operational costs while aligning digital strategies with the European Green Deal. For society, the project promotes transparency and trust in AI by visualizing energy consumption, hardware utilization, and environmental footprint, complementing EU initiatives such as the AI Act and the Sustainable Development Goals.
The framework’s knowledge graph also enables transparent reporting and reproducible benchmarking of sustainability indicators for regulatory compliance.

\section{Current Stage}

SustainML has entered its final project phase, following more than two and a half years of development since its start in October 2022. 
The duration of this phase extends until June 2026 and is dedicated to consolidating and validating the complete framework across industrial and academic environments. 
All major software pipelines and tool implementations, covering model ingestion, hardware telemetry, energy monitoring, and optimisation feedback are fully implemented and integrated into the SustainML workflow. 
The consortium is now focusing on refining the knowledge representation and processing framework that underpins the system’s adaptive intelligence.
This includes finalising the knowledge graph for storing and retrieving efficiency patterns across models, datasets, and hardware configurations, as well as extending its inference capabilities for automated recommendation and cross-device generalisation. 
Ongoing work also expands hardware and model coverage, enabling the framework to support a broader range of accelerator types, edge devices, and ML architectures. 
By the project’s conclusion, SustainML will provide a validated, end-to-end reference implementation for sustainable, energy-aware machine learning, demonstrating reproducibility, scalability, and practical adoption across heterogeneous computing environments.

\section{Consortium}

\textbf{DFKI – German Research Center for Artificial Intelligence.} DFKI is Europe’s largest non-profit AI research institute, operating research facilities across Germany with 24 specialised departments.  Its expertise spans machine learning, robotics, and cognitive systems. DFKI leads the conceptual definition of AI-waste and develops the semantic representation framework for mapping user requirements to energy-optimized ML models, forming a cornerstone of the SustainML methodology.

\textbf{eProsima.} eProsima is an innovative Spanish SME that develops high-performance networking middleware for distributed systems.  Its Fast DDS and Safe DDS products deliver low-latency, high-throughput communication for robotic and AI applications and are fully compliant with the DDS standard. Within SustainML, eProsima contributes its middleware and software-integration expertise to the development of the project’s unified architecture and orchestration framework, ensuring interoperability across hardware and software components.

\textbf{Inria - National Institute for Research in Digital Science and Technology.} Inria is France’s national research institute for digital science and technology, employing over 2{,}400 scientists across eight research centres.  With its strong focus on human–AI interaction and visualization, Inria contributes research on user-centric design principles that allow developers to transparently explore trade-offs between model performance, energy consumption and environmental impact, fostering interpretability and trust in sustainable AI systems.

\textbf{RPTU – University of Kaiserslautern-Landau.} RPTU is a research-intensive university in Rhineland-Palatinate with about 20.000 students and a strong profile in microelectronics and embedded systems. Its Microelectronic Systems Design group provides expertise in hardware acceleration and design-space exploration, contributing to the creation of energy-efficient hardware templates and simulation environments for ML workloads within the SustainML framework.

\textbf{IBM Research.} IBM Research is the world’s largest corporate research organisation, with twelve laboratories on six continents.  The Zurich Lab brings decades of experience in AI for industry and scientific computing.  In SustainML, IBM develops demonstrators for industrial inspection and infrastructure monitoring, applying the project’s energy-aware methods in real-world validation scenarios to bridge research innovation and industrial adoption.

\textbf{KU - University of Copenhagen.} KU is Denmark’s largest research university, with more than 38{,}000 students and 9{,}000 employees across six faculties.  Its Machine Learning Section conducts cutting-edge research in probabilistic modelling, information retrieval, and efficient learning algorithms.  In SustainML, KU provides foundational research on algorithmic efficiency and energy-aware model optimization, linking theoretical advances to lifecycle-aware sustainability metrics.

\section*{Acknowledgment}
This project is funded by the European Union’s Horizon Europe research and innovation programme under grant agreement No.~101070408 (SustainML).

\bibliographystyle{IEEEtran}
\bibliography{ref}

\end{document}